\pdfoutput=1
\documentclass[letterpaper]{article} 
\usepackage{aaai2027}  
\copyrighttext{Preprint. To appear in Proceedings of the 41st AAAI Conference on Artificial Intelligence (AAAI-27). Copyright \copyright\space 2027, Association for the Advancement of Artificial Intelligence (www.aaai.org). All rights reserved.}
\usepackage[hyphens]{url}  
\usepackage{graphicx} 
\usepackage{natbib}  
\usepackage{caption} 
\usepackage{algorithm}
\usepackage{algorithmic}

\usepackage{booktabs}

\usepackage{amsmath,amssymb}
\graphicspath{{Figures/}{./}}

\title{Firefly: Multiplier-Free Spiking State-Space Models for Bit-Exact Parallel On-Device Deployment}
\author{
    Si Yong Lee\textsuperscript{\rm 1},
    Hawon Park\textsuperscript{\rm 1},
    Ryangjin Lee\textsuperscript{\rm 1},
    Yoon Seok Yang\textsuperscript{\rm 2}\corresponding
}
\affiliations{
    \textsuperscript{\rm 1}Department of Computer Science, Stony Brook University\\
    \textsuperscript{\rm 2}Department of Computer Science, The State University of New York, Korea\\
    siyong.lee@stonybrook.edu, yoonseok.yang@sunykorea.ac.kr
}

\begin{document}
\maketitle

\begin{abstract}
Spiking neural networks promise multiplier-free inference, but in practice their
recurrences and projections still perform real multiplies, and the claimed efficiency is
simulated rather than measured on hardware. We present Firefly, a spike-driven
state-space model that we deploy as a fully multiplier-free integer pipeline,
bit-exact on a real neuromorphic system-on-chip (SoC). Every heavy weight layer consumes binary
spikes and the inter-block residual is itself a spike stream, so the backbone is
accumulate-only; two-term additive powers of two then remove the last scalar multiplies,
leaving no multiplier anywhere in the spike core, without retraining and within $+0.42/+0.13/-0.11$\,pp of multiply-using int8 accuracy. Two
design choices make this deployment exact and parallel: a gated soft-reset core written
as a fixed-point iterate, so the parallel scan used in training and the sequential sweep
used at inference evaluate the same recurrence (zero label-level train--deploy gap, bit-exact in integer arithmetic); and an input-projected
gate, decoupled from the recurrent state, whose integer logit reduces consistently across
channel-partitioned cores. Across PTB, ADFTD, and PTB-XL, trained FP32 Firefly matches
the strongest transformer baselines at $11$--$110\times$ fewer parameters and one to three orders of
magnitude lower estimated energy by op count (while outperforming a prior spike-based SSM by $+6.8$\,pp on PTB), and we verify the hardware claims directly: the
on-device integer firmware is bit-exact against the integer reference on every full test set (PTB, ADFTD, PTB-XL) and stays within $0.2$--$0.9$\,pp of FP32
accuracy on each (on PTB, $87.18\%$ FP32; $86.99\%$ multiply-using int8,
$87.41\%$ multiplier-free); the channel-parallel mapping that the input-projected gate
makes possible runs at $0.44$\,s/sample, an $8.38\times$ end-to-end speedup over the scalar layer-partitioned
baseline ($2.40$--$2.66\times$ from parallel mapping alone).
\end{abstract}

\begin{links}
    \link{Code}{https://github.com/Brain-Inspired-Computing-Lab/Firefly}
\end{links}

\section{Introduction}

Spiking neural networks (SNNs) compute with binary events, replacing the
multiply--accumulate of conventional networks with an accumulate of active
inputs. On neuromorphic hardware this is naturally multiplier-free and
event-sparse, which is attractive for always-on biomedical monitoring (continuous
ECG or EEG on wearable and implantable devices), where energy and latency budgets
are tight and signals are long. Clinical streams in our benchmarks arrive at $250$--$256$\,Hz with cues in
sparse events such as heartbeat peaks and EEG bursts. Dense transformers need $0.8$--$8$\,MB
of int8 weights ($2$--$20\times$ our $384$\,KiB prototype RAM), whereas Firefly fits in
$73$\,KiB ($16\%$ firing, $14\%$ gated off) while per-window normalization suppresses
baseline wander and muscle noise.

Realizing this promise on a recurrent sequence model, however, runs into two
practical obstacles. First, a train--deploy gap: efficient training of a
spiking recurrence uses parallel approximations of the neuron dynamics, but a
streaming device runs the exact sequential dynamics; when the two differ, accuracy
trained in simulation is lost at deployment. Second, an evaluation gap:
efficiency is typically estimated from synaptic-operation counts, not measured on
real hardware, and the integer pipeline that the deployed hardware actually executes is rarely shown
to reproduce the trained network exactly.

We address both with Firefly, a spike-driven state-space model (SSM)
for physiological time series, together with a bit-exact deployment on MindCore, an
FPGA-prototyped neuromorphic system-on-chip (SoC) \citep{park2025mindcore}. The model keeps every heavy weight layer in the
accumulate-only regime by carrying a binary spike stream through the residual path,
and resolves the coupling between spikes and membrane state with a fixed-pass
fixed-point iterate that evaluates the same recurrence whether the
sequence is evaluated by a parallel scan over time (training) or swept one timestep at
a time (on-device inference). An input-projected gate provides
event selectivity while remaining independent of the recurrent state, which makes it
computable in one parallel pass (no time recurrence) and cheap to reduce across cores. A power-of-two
integer pipeline then turns every rescaling into a shift, with its scarce state precision
set by calibration rather than by hand. The deployed pipeline is finally made
fully multiplier-free: two-term additive powers of two remove the backbone's last
scalar multiplies (the leak, the gate, and the input/output projections), so no multiplier
remains anywhere in the spike core, with no retraining and within $+0.42/+0.13/-0.11$\,pp of multiply-using int8 accuracy.

Our contributions are:
\begin{itemize}
\item A spike-driven SSM in which the residual stream is binary and all heavy
      weight layers are accumulate-only ($98.6\%$ of weight operations), with a soft-reset state-space core that is
      schedule-invariant: the same iterate is trained by a parallel scan and
      deployed as a sequential sweep, giving zero label-level
      train--deploy gap (vs.\ $-20.3$\,pp under ideal LIF deployment on PTB) and no retraining.
\item A parallel input-projected gate, decoupled from the recurrent state so that
      the whole gate sequence has constant temporal parallel depth and its logit is an
      associative integer sum, turning the per-timestep cross-channel coupling of a
      state-dependent gate ($1{,}200$ syncs/PTB sample) into a single per-block integer all-reduce and making
      bit-exact channel-parallel deployment possible.
\item A bit-exact power-of-two int8 deployment on the FPGA-prototyped MindCore neuromorphic
      SoC, with test-independent calibration-driven precision allocation and an analysis showing that,
      absent normalization, state-quantization error compounds along time and depth, so
      the recurrent state, not the weights, is the precision bottleneck.
\item \emph{Mul-Free Firefly}, the fully multiplier-free deployed form that
      removes the network's last real multiplies (the per-channel state leak, the
      event-gate logit, and the input/output projections) by constraining them to
      two-term additive powers of two (shift-and-add), leaving no multiplier anywhere
      in the spike core.
\end{itemize}

Together these make Firefly a fully multiplier-free spiking
SSM verified bit-exact on real hardware. Across PTB, ADFTD, and PTB-XL, trained Firefly
matches the strongest transformer baselines at $11$--$110\times$ fewer parameters and
one to three orders of magnitude lower estimated op-count energy, while deployed
multiplier-free Firefly runs channel-parallel at sub-watt dynamic power.

\section{Related Work}

\paragraph{State-Space Models and Spiking Variants.}
State-space models have emerged as a linear-time alternative to the quadratic
self-attention of Transformers \citep{vaswani2017attention}. Structured SSMs
\citep{gu2022s4,smith2023s5} and their convolutional and gated successors
\citep{fu2023hungry,poli2023hyena} model long sequences efficiently, and the selective
SSM Mamba \citep{gu2023mamba}, together with its duality with attention
\citep{dao2024mamba2}, matches Transformer quality with linear-time recurrences, and has
since been carried to vision and biomedical imaging
\citep{liu2024vmamba,zhu2024visionmamba,ma2024umamba,wang2024mambaunet}. Spiking counterparts bring
event-driven computation to sequence models: spike-driven Transformers
\citep{yao2023spikedriven,zhou2023spikformer,yao2024spikev2}, spiking language models
\citep{zhu2023spikegpt}, and spiking state-space
models \citep{shen2024spikingssm,zhong2024spikessm} replace multiply--accumulate with accumulate on
binary events, but typically retain real-valued operands in parts of the recurrence or
the projections, so only some layers are accumulate-only.
Closest to our work, SpikeMamba \citep{lee2026spikemamba} maps a selective state space onto
leaky integrate-and-fire neurons with a state-dependent gate reading channel-mean
spike rate and membrane variance. This gate couples state and gate in time (forcing
sequential training) and across channels ($1{,}200$ syncs/PTB sample if
partitioned), while keeping LayerNorm, SiLU, and continuous encoder/mixing inputs
($48\%$ vs.\ Firefly's $98.6\%$ accumulate-only weight ops) with only $45$\,nm energy estimates. Firefly
reformulates both couplings (Table~\ref{tab:vs_v1}): an input-projected gate replaces
per-timestep reductions with one per-block all-reduce, and a fixed-point soft-reset core
aligns parallel training with sequential deployment on MindCore \citep{park2025mindcore}.

\begin{table}[t]
\centering
\small
\setlength{\tabcolsep}{1.1mm}
\begin{tabular}{lll}
\toprule
\textbf{Axis} & \textbf{SpikeMamba} & \textbf{Firefly (ours)}\\
\midrule
Gate input    & Joint $(s_t, v_t)$ & Window $z_{t-4:t}$\\
Time depth    & $\Omega(L)$ serial & $O(1)$ gate, $O(\log L)$ scan\\
Syncs / PTB   & $1{,}200$ / sample & $13$ ($4$ gate + $9$ gather)\\
Neuron        & Sequential LIF     & $K{=}2$ fixed-point\\
Resid./Norm   & Float / LayerNorm  & Binary / folded BN\\
AC weights    & $48\%$ of ops      & $98.6\%$ of ops\\
Scalar / HW   & Float; $45$\,nm    & $2$-term shift-add; FPGA\\
\bottomrule
\end{tabular}
\caption{SpikeMamba~\citep{lee2026spikemamba} vs.\ Firefly (matched budget).}
\label{tab:vs_v1}
\end{table}

\paragraph{Training Spiking Recurrences.}
Directly training spiking networks with surrogate gradients
\citep{neftci2019surrogate,fang2021incorporating,tavanaei2019deep,eshraghian2023training},
or hybrid ANN--SNN conversion with timing-based fine-tuning \citep{rathi2020enabling},
enables backpropagation through non-differentiable spikes, and parallel formulations
accelerate training over sequential backpropagation-through-time. \citet{feng2025fpt}
use constant-pass fixed-point iteration for parallel training and deploy the sequential
neuron, causing a train--deploy gap ($-20.3$\,pp on PTB). Our core instead defines the
two-pass fixed-point iterate over exact affine prefix recurrences
\citep{blelloch1990prefix} as the model in both training and deployment.

\begin{figure*}[t]
\centering
\includegraphics[width=\textwidth]{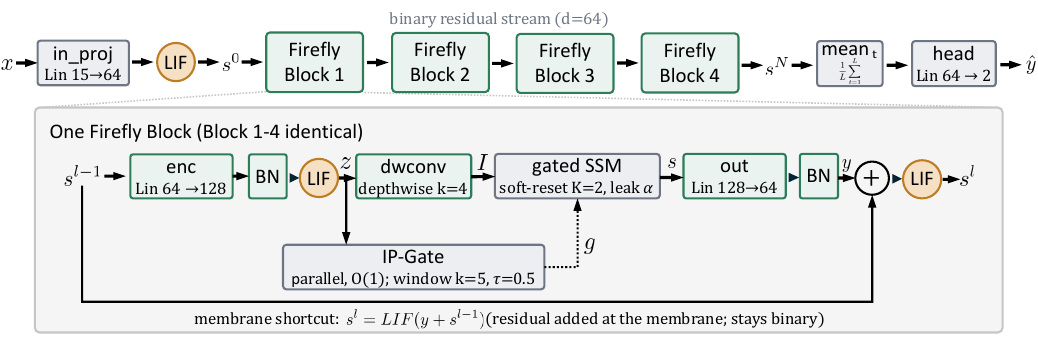}
\caption{Firefly. Top: the backbone (input embedding, four Firefly blocks
$N{=}4$ with membrane shortcuts, and a rate-decoding readout); the inter-block residual
stream is binary. Bottom: one block (all four identical). The gated soft-reset
state-space core is a $K{=}2$ fixed-point iterate whose parallel-scan (training) and
sequential (deploy) evaluations are identical, and its gate is input-projected, computed
in one parallel pass from the block input $z$. Every heavy weight layer consumes binary
spikes and is accumulate-only~\eqref{eq:ac}; batch-norm folds into the preceding weights
at inference; the shortcut is added at the membrane.}
\label{fig:arch}
\end{figure*}

\paragraph{SNN Quantization and Deployment.}
Integer-only \citep{jacob2018quantization}, Hessian-based mixed-precision
\citep{dong2019hawq}, and additive power-of-two \citep{li2020apot} quantization are
well studied for feed-forward networks, motivated by the fact that memory traffic and
multiply--accumulate dominate the energy of dense inference \citep{horowitz2014energy}
and by the constraints of edge and neuromorphic deployment
\citep{chen2019edge,davies2021loihi}. \citet{li2025mfi} achieve multiplication-free feedforward spiking MLPs via binary-input BN folding, but retain first-layer and floating-point leak multiplies without hardware validation. Our
setting differs on three counts: the target is a normalization-free recurrent
spiking state, where quantization error compounds temporally, a regime
feed-forward sensitivity does not capture; the pipeline must remain shift-only
(multiplier-free, including the leak, gate, and projections) and bit-exact for the accumulate hardware; and per-stage
scales are set by test-independent calibration rather than hand-tuning. Deployment reports for SNNs,
moreover, seldom demonstrate a bit-exact match between the integer reference and the
deployed integer firmware; we close this loop end-to-end.

\paragraph{Spiking Residuals, Normalization, and Neurons.}
We adopt a membrane-shortcut residual \citep{he2016resnet,fang2021sewresnet,hu2024advancing}
so the carried stream stays binary, and normalize the pre-spike current with a
threshold-dependent batch normalization \citep{ioffe2015batchnorm,zheng2021tdbn} rather
than the layer normalization \citep{ba2016layernorm} used by prior spiking SSMs, keeping
the state normalization-free; the state-mixing depthwise convolution
\citep{chollet2017xception} is likewise accumulate-only. Spikes use the standard
parameter-free LIF neuron \citep{gerstner2002spiking,fang2023spikingjelly}.

\paragraph{Medical Time-Series Models.}
For physiological time series \citep{craik2019eeg,kachuee2018ecg}, many efficient,
decomposition-based, and non-attention Transformers target long sequences
\citep{zhou2021informer,wu2021autoformer,zhou2022fedformer,nie2023patchtst,zhang2023crossformer,zeng2023dlinear,liu2022nonstationary,wu2023timesnet};
Medformer \citep{wang2024medformer} specializes them to medical classification and
provides our subject-independent benchmark. Unlike our model, these dense baselines
require the full sequence and multiply--accumulate arithmetic.

\section{Method}

\paragraph{Notation.}
$L$ is the sequence length (temporal axis; PTB $L{=}300$), $B$ the batch, $D$ the
channel width. $x_t\in\mathbb{R}^{C_{\mathrm{in}}}$ is the input, $s_t\in\{0,1\}^{D}$
a binary spike vector, $v_t\in\mathbb{R}^{D}$ a membrane potential,
$\alpha\in(0,1)^{D}$ the per-channel leak of the state-space core, $V_{\mathrm{th}}$
the firing threshold, $g_t\in\{0,1\}$ the event gate, and $\Theta(\cdot)$ the
Heaviside step. All vector operations are elementwise over the $D$ channels.

\paragraph{Toward Zero Multipliers.}
A linear map $y=Wa$ with binary input $a\in\{0,1\}^{n}$ reduces to
\begin{equation}
y \;=\; \sum_{k=1}^{n} a_k\,W_{:,k}\;=\;\sum_{k:\,a_k=1} W_{:,k},
\label{eq:ac}
\end{equation}
an accumulation of active columns, with no multiplications. Firefly holds \emph{every}
heavy weight layer in this regime (continuous values live only inside a neuron, never
entering a heavy map), whereas prior spiking SSMs keep real-valued operands in the
encoder, gate, or readout. Only a handful of scalar multiplies then remain (leak, gate,
and projections), which Mul-Free Firefly later removes entirely.

\begin{figure*}[t]
\centering
\includegraphics[width=0.9\textwidth]{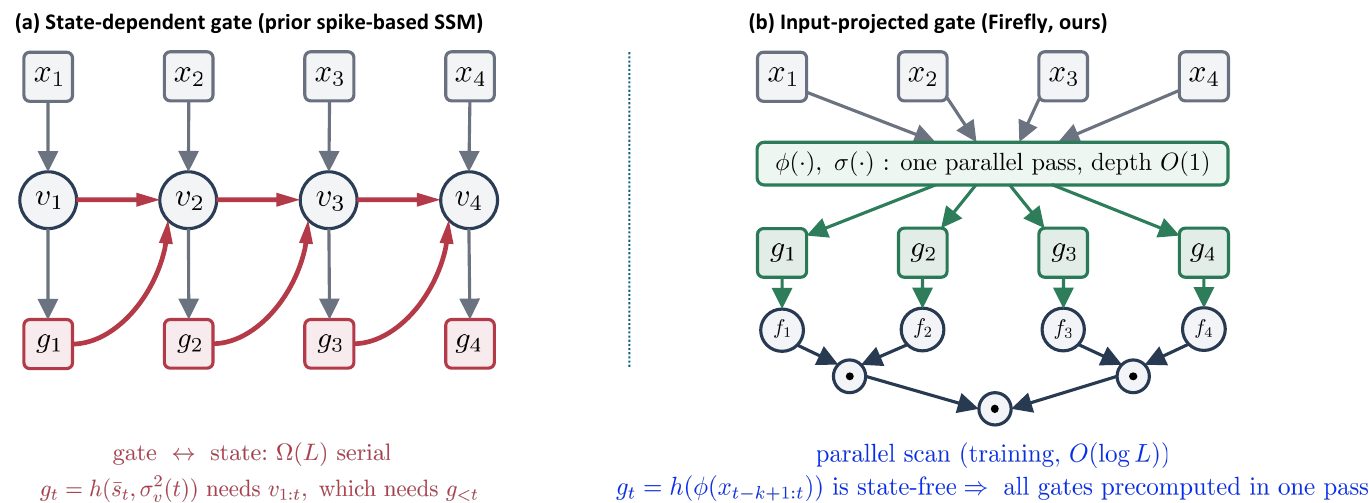}
\caption{Why the gate must be input-projected.
(a)~The state-dependent gate reads the joint recurrent state, so channel partitioning would
demand an all-gather every timestep. (b)~The input-projected gate depends only on a fixed
input window, so its gates reduce by one integer all-reduce and the recurrence deploys
sequentially or channel-parallel with \emph{identical} spikes (Fig.~\ref{fig:parallel}).}
\label{fig:ipgate}
\end{figure*}

\paragraph{Architecture.}
The network is a stack of $N$ \emph{Firefly blocks} over a binary stream
$s^{(\ell)}\in\{0,1\}^{B\times L\times D}$. A parameter-free LIF activation
neuron $\mathcal{N}(\cdot)$ maps a continuous current sequence to binary spikes, and
$\mathrm{BN}(\cdot)$ is a batch normalization folded into the preceding weights at
inference. With binary input $s^{(0)}=\mathcal{N}(x\,W_{\mathrm{in}}^{\top})$, each
Firefly block $\ell$ (a membrane-shortcut residual) is
\begin{align}
z &= \mathcal{N}\!\big(\mathrm{BN}(s^{(\ell-1)}W_{\mathrm{enc}}^{\top})\big)
   && \in\{0,1\}^{D'} \label{eq:b1}\\
g &= \mathrm{IPGate}(z) \in\{0,1\}^{L} && \text{(parallel)} \label{eq:b2}\\
s &= \mathrm{GatedSSM}\big(z;\,g,\,W_{\mathrm{dw}},\,\alpha\big) && \in\{0,1\}^{D'}
   \label{eq:b3}\\
y &= \mathrm{BN}\!\big(s\,W_{\mathrm{out}}^{\top}\big) && \in\mathbb{R}^{D}
   \label{eq:b4}\\
s^{(\ell)} &= \mathcal{N}\big(y + s^{(\ell-1)}\big) && \in\{0,1\}^{D},
   \label{eq:b5}
\end{align}
Block $\ell$ encodes the incoming spikes into an expanded hidden $z$~\eqref{eq:b1},
forms an event gate from it~\eqref{eq:b2}, mixes $z$ over time in the gated
state-space core~\eqref{eq:b3}, projects back to width $D$~\eqref{eq:b4}, and re-spikes the
sum with the membrane shortcut~\eqref{eq:b5}. Here $D'{=}eD$ (expansion $e$),
$W_{\mathrm{dw}}$ is a causal depthwise convolution, and the shortcut is added at the
membrane so the carried tensor $s^{(\ell)}$ stays binary. The three per-block heavy maps $W_{\mathrm{enc}},W_{\mathrm{dw}},W_{\mathrm{out}}$
all receive binary inputs and are therefore accumulate-only~\eqref{eq:ac} ($98.6\%$ of weight operations). Readout is
a rate decode $\hat y=W_{\mathrm{head}}\big(\tfrac1L\sum_t s^{(N)}_t\big)$, where $1/L$ folds into the quantized head scale so hardware uses exact spike counts. The full
model is shown in Fig.~\ref{fig:arch}, summarized in Algorithm~\ref{alg:infer}, and contrasted with SpikeMamba in Table~\ref{tab:vs_v1}.

\begin{figure*}[t]
\centering
\includegraphics[width=\textwidth]{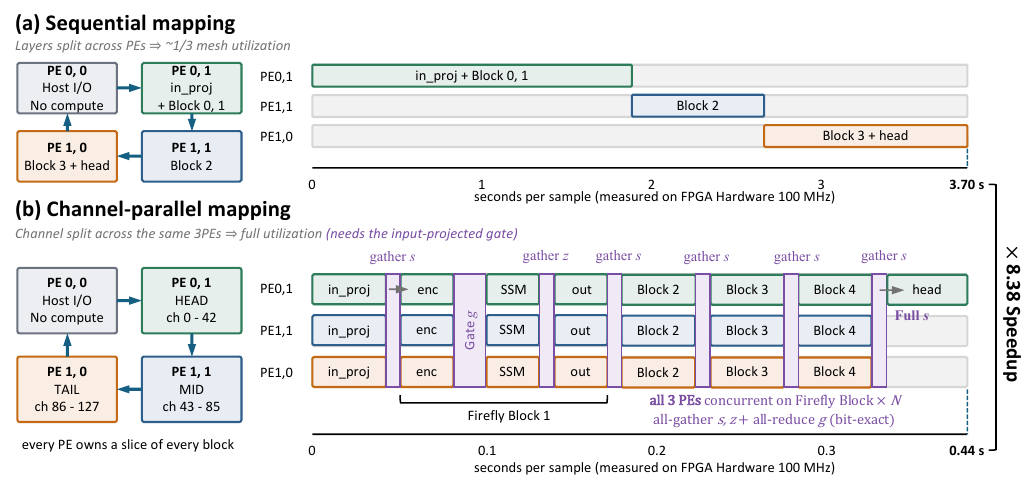}
\caption{Layer-partitioned vs.\ channel-parallel deployment on three PEs. (a)~Layer-partitioned mapping (labeled \emph{Sequential} in diagram) activates one PE at
a time ($\sim$1/3 utilization, $3.70$\,s scalar and $1.56$\,s vector).
(b)~Channel-parallel mapping gives each PE a channel slice of every block, communicating only via bit-packed spike all-gathers and one integer gate all-reduce~\eqref{eq:ipgate} (bit-exact to (a)). Matched-kernel parallel mapping yields $2.40$--$2.66\times$ speedup, reaching $0.65$\,s vector and $0.44$\,s multiplier-free ($8.38\times$ end-to-end, Table~\ref{tab:hw}).}
\label{fig:parallel}
\end{figure*}

\paragraph{Parallel Input-Projected Gating.}
A state-dependent gate that reads the instantaneous spike-rate and membrane variance
has an $\Omega(L)$ sequential dependency because those
statistics depend on past gates (Fig.~\ref{fig:ipgate}). We instead compute the gate from the input spikes
$z$ with a short window $k$,
\begin{equation}
\begin{aligned}
\phi(z_t) &= \big[\,\mathrm{AvgPool}_k(z^2)_t \,\|\, |z_t-z_{t-1}|\,\big],\\
g_t &= \Theta\!\big(\sigma(w_g^{\top}\phi(z_t)+b_g)-\tau\big),
\end{aligned}
\label{eq:ipgate}
\end{equation}
which depends only on the fixed input window $z_{t-k+1:t}$ ($k{=}5$) and not on $v$ or $g_{<t}$;
hence $\{g_t\}$ has $O(1)$ temporal parallel depth with respect to $L$. On binary $z$, $z^2{=}z$, so the first term
is a local firing rate and $|\Delta z|$ marks spike transitions, a natural event
signal (in integer hardware, $\mathrm{AvgPool}_k$ is a $k$-step spike count with $1/k$ folded into the quantized gate weights). Training keeps the forward hard and the backward smooth with a
straight-through estimator. Because the logit $w_g^{\top}\phi(z_t)+b_g$ is an
associative sum over channels, channel-partitioned cores each contribute a partial
sum and a single integer all-reduce yields identical gates on every core, the
property that makes the channel-parallel deployment of the next section possible
(Fig.~\ref{fig:parallel}).

\paragraph{Schedule-Invariant State-Space Core.}
The motivating gated soft-reset LIF recurrence with input current
$I=W_{\mathrm{dw}}{*}z$ and zero initial state ($v_0{=}\mathbf{0}$) holds the membrane
state whenever the gate is closed ($g_t{=}0$, no leak, no input, no spike, analogous to
$\Delta_t{=}0$ in selective SSMs):
\begin{equation}
\begin{aligned}
\tilde v_t &=g_t(\alpha\odot v_{t-1}+I_t)+(1-g_t)v_{t-1},\\
s_t &=g_t\,\Theta(\tilde v_t-V_{\mathrm{th}}),\qquad
     v_t=\tilde v_t-V_{\mathrm{th}}\,s_t.
\end{aligned}
\label{eq:lif}
\end{equation}
Absorbing the gate into coefficients, the reset-free membrane $\hat v$ ($\hat v_0{=}\mathbf{0}$) obeys an affine
recurrence,
\begin{equation}
\begin{aligned}
\hat v_t &= a_t\,\hat v_{t-1}+b_t = \mathrm{Scan}(a,b)_t,\\
a_t &= g_t\alpha+(1-g_t)\mathbf 1,\quad b_t=g_tI_t,
\end{aligned}
\label{eq:affine}
\end{equation}
where $\mathrm{Scan}(a,u)_t = a_t\,\mathrm{Scan}(a,u)_{t-1} + u_t$ with $\mathrm{Scan}(a,u)_0{=}\mathbf{0}$.

The affine composition $(a_2,b_2)\bullet(a_1,b_1)=(a_2a_1,\,a_2b_1+b_2)$ is associative
with identity $(\mathbf1,\mathbf0)$, so the prefix products
and $\hat v$ are computable either by a parallel scan in
$O(\log L)$ depth (training) or by one causal sweep in $O(L)$ (inference). The soft
reset is linear in $s$ and propagates through $a_t$, so any fixed point $(s,v)$ of~\eqref{eq:lif} satisfies $v=\hat v-\mathrm{Scan}(a,V_{\mathrm{th}}s)$. Defining the zero-padded lag $\mathrm{shift}(v)_t=v_{t-1}$ ($\mathrm{shift}(v)_1{=}\mathbf{0}$), the coupling between $s$ and $v$ is resolved by a $K$-pass
fixed-point iterate initialized from $\hat v$:
\begin{equation}
\begin{aligned}
s^{(0)} &= g\odot\Theta(\hat v-V_{\mathrm{th}}),\\
v^{(j)} &= \hat v-\mathrm{Scan}(a,\,V_{\mathrm{th}}s^{(j-1)}),\\
s^{(j)} &= g\odot\Theta\!\big(a\,\mathrm{shift}(v^{(j)})+b-V_{\mathrm{th}}\big),
\quad j=1..K,
\end{aligned}
\label{eq:fixedpoint}
\end{equation}
returning $s^{(K)}$ in $K{+}1$ affine passes. We fix $K{=}2$ and treat
\eqref{eq:fixedpoint} itself as the model, at training and at inference (\eqref{eq:lif} is its motivating fixed-point equation).

Every quantity in \eqref{eq:fixedpoint} is a composition of pointwise maps and exact
affine prefix recurrences, so the parallel-scan evaluation (training; depth
$\Theta(K\log L)$) and the sequential causal evaluation (inference; $K{+}1$ streaming
sweeps, $O(D')$ state) evaluate the same recurrence. We call this property
\emph{schedule invariance}: in exact arithmetic and in our deterministic integer deployment pipeline, both schedules are bit-identical with no retraining. In FP32, non-associative rounding flips $2{,}444$ of $422$M spikes across $14$ of $9{,}368$ PTB samples with zero label changes ($9{,}368/9{,}368$ identical, $87.18\%$). By contrast, deploying the same weights with the ideal sequential LIF~\eqref{eq:lif} (as in \citet{feng2025fpt}) collapses PTB accuracy to $66.87\%$ ($-20.3$\,pp).

\begin{algorithm}[t]
\caption{Firefly Multiplier-Free Parallel Inference}
\label{alg:infer}
\small
\begin{algorithmic}[1]
\REQUIRE Input $x^q$ (int16, $2^3$), PE slice $C_p$, $N{=}4$.
\STATE \textbf{in\_proj:} 2-term shift-add$(x^q, W_{\mathrm{in}}^q)$, shift+bias, LIF $\to s^{(0)}_{C_p}$.
\FOR{block $\ell = 1$ to $N$}
    \STATE Bit-packed ring all-gather of $s^{(\ell-1)}$.
    \STATE \textbf{enc:} Accum.\ active $W_{\mathrm{enc},C_p}^q$, shift+BN bias, LIF $\to z_{C_p}$.
    \STATE \textbf{IP-Gate:} Partial int32 logit ($5$-step count, $|\Delta z_{C_p}|$), all-reduce, sign $\to g$.
    \STATE \textbf{SSM ($C_p$):} $I{=}\text{dwconv}_4(z_{C_p})$, $K{=}2$ passes~\eqref{eq:fixedpoint}, hold ($g_t{=}0$), 2-shift leak~\eqref{eq:apot} $\to s_{C_p}$.
    \STATE Bit-packed ring all-gather of $s$.
    \STATE \textbf{out:} Accum.\ $W_{\mathrm{out},C_p}^q$, shift+bias, $+s^{(\ell-1)}_{C_p}$, LIF $\to s^{(\ell)}_{C_p}$.
\ENDFOR
\STATE Gather $s^{(N)}$; \textbf{head:} $\sum_t s^{(N)}_t$, 2-term $W_{\mathrm{head}}^q$, argmax.
\end{algorithmic}
\end{algorithm}

\begin{table*}[t]
\centering
\small
\setlength{\tabcolsep}{1.2mm}
\begin{tabular}{l c r c c c c c r}
\toprule
\textbf{Model} & \textbf{SNN} & \textbf{Params} & \textbf{Acc}\,$\uparrow$ & \textbf{Prec}\,$\uparrow$ & \textbf{Rec}\,$\uparrow$ & \textbf{F1}\,$\uparrow$ & \textbf{AUR}\,$\uparrow$ & \textbf{Est.\,En.}\,$\downarrow$\\
 & & & (\%) & (\%) & (\%) & (\%) & (\%) & ($\mu$J)\\
\midrule
\multicolumn{9}{l}{\textit{PTB (2-class: myocardial infarction vs.\ healthy control)}}\\
SpikeMamba~\citep{lee2026spikemamba} & \checkmark & 75{,}254 & 80.34 & 80.61 & \textbf{93.84} & \textbf{86.72} & 84.35 & 4.69\\
\textbf{Firefly (FP32)} & \checkmark & \textbf{73{,}094} & \textbf{87.18} ($86.4{\pm}0.9$) & 87.79 & 82.82 & 84.61 & \textbf{92.84} & 5.33\,/\,\textbf{3.13}\\
\addlinespace[0.12em]
Mamba (4L-46D)~\citep{gu2023mamba} & -- & 75{,}557 & 81.90 & 86.26 & 73.61 & 76.06 & 91.22 & 125.38\\
iTransformer~\citep{liu2024itransformer} & -- & 837{,}506 & 83.89 & \textbf{88.25} & 76.39 & 79.06 & 91.18 & 58.52\\
MTST~\citep{zhang2024mtst} & -- & 2{,}602{,}498 & 76.59 & 79.88 & 66.31 & 67.38 & 86.86 & 2{,}996.87\\
Reformer~\citep{kitaev2020reformer} & -- & 777{,}602 & 77.96 & 81.72 & 68.20 & 69.65 & 91.13 & 1{,}161.41\\
Medformer~\citep{wang2024medformer} & -- & 5{,}996{,}802 & 83.50 & 85.19 & 77.11 & 79.18 & 92.81 & 1{,}770.33\\
\midrule
\multicolumn{9}{l}{\textit{ADFTD (3-class: Alzheimer's / frontotemporal dementia / control EEG)}}\\
SpikeMamba & \checkmark & 75{,}543 & 52.28 & 34.58 & 43.26 & 38.16 & 62.44 & 4.08\\
\textbf{Firefly (FP32)} & \checkmark & \textbf{73{,}415} & \textbf{53.90} ($54.0{\pm}0.1$) & \textbf{54.28} & 45.49 & 41.50 & 66.04 & 4.93\,/\,\textbf{2.81}\\
\textbf{Firefly (class-wt., $n{=}3$)} & \checkmark & \textbf{73{,}415} & 53.2${\pm}$1.0 & 51.7$^\dagger$ & 51.8$^\dagger$ & \textbf{51.1${\pm}$1.1} & 69.3${\pm}$0.6 & 5.38\,/\,3.26\\
\addlinespace[0.12em]
Mamba (4L-46D)          & --         & 75{,}765 & 50.45 & 48.89 & 47.45 & 47.87 & 66.19 & 107.21\\
iTransformer            & --         & 835{,}331 & 52.60 & 46.79 & 47.28 & 46.79 & 67.26 & 74.18\\
MTST                    & --         & 2{,}731{,}139 & 45.60 & 44.70 & 45.05 & 44.31 & 62.50 & 3{,}262.22\\
Reformer                & --         & 800{,}643 & 50.78 & 49.64 & 49.89 & 47.94 & 69.17 & 993.03\\
Medformer               & --         & 7{,}975{,}683 & 53.27 & 51.02 & \textbf{50.71} & 50.65 & \textbf{70.93} & 1{,}699.20\\
\midrule
\multicolumn{9}{l}{\textit{PTB-XL (5-class ECG: NORM / MI / STTC / CD / HYP)}}\\
SpikeMamba & \checkmark & 75{,}161 & 72.93 & 64.92 & 59.51 & 61.27 & 89.26 & 3.97\\
\textbf{Firefly (FP32)} & \checkmark & \textbf{73{,}097} & \textbf{73.12} ($73.08{\pm}0.05$) & 64.19 & 58.97 & 60.09 & 88.87 & 4.23\,/\,\textbf{2.57}\\
\addlinespace[0.12em]
Mamba (4L-46D)          & --         & 75{,}491 & 73.09 & \textbf{65.58} & 58.05 & 59.42 & 89.34 & 104.32\\
iTransformer            & --         & 834{,}949 & 69.28 & 59.59 & 54.62 & 56.20 & 86.71 & 46.23\\
MTST                    & --         & 2{,}733{,}061 & 72.14 & 63.84 & 60.01 & 61.43 & 88.97 & 1{,}966.86\\
Reformer                & --         & 859{,}653 & 71.72 & 63.12 & 59.20 & 60.69 & 88.80 & 966.96\\
Medformer               & --         & 7{,}673{,}349 & 72.87 & 64.14 & \textbf{60.60} & \textbf{62.02} & \textbf{89.66} & 1{,}601.10\\
\bottomrule
\end{tabular}
\caption{Trained FP32 accuracy and $45$\,nm op-count estimated energy ($\mu$J, deployed int8 in Table~\ref{tab:hw}) on the
subject-independent split of \citet{wang2024medformer}, with spiking models first. Firefly Acc lists the deployed checkpoint and multi-seed mean$\pm$std (PTB $n{=}5$, ADFTD $n{=}4$, PTB-XL $n{=}3$), and class-wt.\ uses inverse-frequency weights ($^\dagger$single-seed Prec/Rec). Prec/Rec/F1 are macro-averaged. Firefly \emph{Est.\,En.} reports base\,/\,multiplier-free, with the best per column in \textbf{bold}.}
\label{tab:datasets}
\end{table*}

\paragraph{Bit-Exact Integer Pipeline.}
All scales are powers of two, so every requantization is a rounded arithmetic shift $\mathrm{shr}(x,q)=\lfloor(x+2^{q-1})/2^q\rfloor$ (left shift if $q<0$).
Heavy layers use data-free per-output-channel power-of-two int8 weights clamped to $[-127,127]$: for output channel $c$
with exponent $e_c=\lfloor\log_2(127/\max_k|W_{c,k}|)\rfloor$,
\begin{equation}
\begin{aligned}
W^{q}_{c,:} &= \mathrm{clip}\!\big(\lfloor W_{c,:}\,2^{e_c}\rceil,\,-127,\,127\big),\\
y^{q}_c &= \mathrm{clip}_{16}\!\Big(\mathrm{shr}\Big(\textstyle\sum_{k:\,s_k=1}W^{q}_{c,k},\;e_c{-}Q_m\Big)\Big),
\end{aligned}
\label{eq:requant}
\end{equation}
a two's-complement accumulation~\eqref{eq:ac} in int32 followed by one rounded per-channel shift and int16 saturation ($\mathrm{clip}_{16}$). Binary
spikes are exact, so the entire quantization budget falls on the int8 weights and the
scalar recurrent state (int16 inputs at scale $2^3$, int32 gate logits, and int16 currents/membranes at scale $2^{Q_m}$). Calibration uses the first $256$ unlabeled training windows. Raising $Q_m$ per block until membrane drift relative to the $Q_m{=}7$ reference stays below $V_{\mathrm{th}}$ selects int16 $Q_m{=}6$ across all blocks ($V_{\mathrm{th},q}{=}64$, or $80$ on PTB-XL). At inference
the gate threshold $\tau{=}\tfrac12$ turns \eqref{eq:ipgate} into an integer sign
test $g_t=\Theta(w_g^{\top}\phi(z_t)+b_g)$.

\paragraph{Fully Multiplier-Free Deployment (Mul-Free Firefly).}
The accumulate-only backbone still leaves four scalar multiply sites: the state leak
$\alpha\odot v$~\eqref{eq:lif}, the gate logit $w_g^{\top}\phi$~\eqref{eq:ipgate}, the
input projection $x\,W_{\mathrm{in}}^{\top}$, and the rate readout $W_{\mathrm{head}}$.
Each is a product of a compile-time constant with runtime data, so a constant equal to
a signed sum of $K$ powers of two turns the product into $K$ shifts and $K{-}1$ adds:
zero multipliers for any $K$, since a hardware multiplier is needed only for
runtime$\times$runtime products, of which the network has none. A single power of two
($K{=}1$) is too coarse for the leak: forcing $\alpha\!\approx\!0.9$ onto
$\{0.875,0.9375\}$ perturbs a decay that compounds over $L$. Two terms
suffice: we write the per-channel leak as
\begin{equation}
\begin{aligned}
\alpha_c &= 1-2^{-k_{1,c}}-s_c\,2^{-k_{2,c}},\\
\alpha_c v &= v-\mathrm{shr}(v,k_{1,c})-s_c\,\mathrm{shr}(v,k_{2,c}),
\end{aligned}
\label{eq:apot}
\end{equation}
with per-channel $k_{1,c},k_{2,c}$ and sign $s_c\in\{-1,0,1\}$; the projection,
gate, and readout weights are likewise each a signed sum of two powers of two,
$w=\pm2^{e_1}\!\pm2^{e_2}$. Freezing the trained coefficients
onto this grid changes int8 accuracy by $+0.42/+0.13/-0.11$\,pp and, like the recurrence, introduces no
train--deploy gap: the shift-and-add path is
bit-identical to the frozen-float model ($\Delta{=}0$), so no retraining is needed. The
resulting spike core contains no multiplier anywhere, including the readout.

\paragraph{Channel-Parallel Neuromorphic Deployment.}
Within a block the heavy maps are independent per output channel, so each core owns a
channel slice of every block and only the corresponding weight rows; the sole cross-core
traffic is a binary spike all-gather (a concatenation, since spikes are bit-packed and
channel-major) and the integer all-reduce of the gate logit~\eqref{eq:ipgate}
(Fig.~\ref{fig:parallel}). Because every slice touches disjoint output channels with
identical gathered inputs and the gate is thresholded only after the full reduction, the
$P$-core execution is \emph{bit-exact} to the single-core one.

\section{Experiments}

\begin{table*}[t]
\centering
\small
\setlength{\tabcolsep}{3.2pt}
\begin{tabular}{lllrrrrrrr}
\toprule
\textbf{Model} & \textbf{Mapping} & \textbf{Kernel} & \multicolumn{1}{c}{\textbf{Latency}} & \multicolumn{1}{c}{\textbf{Thru.}} & \multicolumn{1}{c}{\textbf{Speedup}} & \multicolumn{1}{c}{\textbf{Dyn.\ Pwr}} & \multicolumn{1}{c}{\textbf{Dyn.\ En.}} & \multicolumn{1}{c}{\textbf{EDP}} & \multicolumn{1}{c}{\textbf{Acc}}\\
 & & & \multicolumn{1}{c}{(s)} & \multicolumn{1}{c}{(inf/s)} & \multicolumn{1}{c}{($\times$)} & \multicolumn{1}{c}{(mW)} & \multicolumn{1}{c}{(mJ)} & \multicolumn{1}{c}{(mJ$\cdot$s)} & \multicolumn{1}{c}{(\%)}\\
\midrule
\multicolumn{10}{l}{\textit{PTB (15 leads, $L{=}300$, 2-class)}}\\
SpikeMamba (our port) & layer-part. & scalar & $3.57$ & $0.28$ & --     & $109$ & $389.02$ & $1389$ & $77.91$\\
\addlinespace[0.12em]
Firefly & layer-part.  & scalar & $3.70$ & $0.27$ & $1.00$ & $114$ & $421.46$ & $1559$ & $86.99$\\
Firefly & layer-part.  & vector & $1.56$ & $0.64$ & $2.37$ & $112$ & $174.94$ & $273$  & $86.99$\\
Firefly & ch.-parallel & vector & $0.65$ & $1.54$ & $5.68$ & $138$ & $89.84$  & $58.4$ & $86.99$\\
Firefly (Mul-Free) & ch.-parallel & vec+mf & $\mathbf{0.44}$ & $\mathbf{2.27}$ & $\mathbf{8.38}$ & $183$ & $\mathbf{80.70}$ & $\mathbf{35.5}$ & $\mathbf{87.41}$\\
\midrule
\multicolumn{10}{l}{\textit{ADFTD (19 channels, $L{=}256$, 3-class)}}\\
SpikeMamba (our port) & layer-part. & scalar & $2.98$ & $0.34$ & --     & $109$ & $324.28$ & $966$ & $49.67$\\
\addlinespace[0.12em]
Firefly & layer-part.  & scalar & $3.18$ & $0.31$ & $1.00$ & $109$ & $346.62$ & $1102$ & $54.16$\\
Firefly & layer-part.  & vector & $1.35$ & $0.74$ & $2.36$ & $109$ & $146.61$ & $197$  & $54.16$\\
Firefly & ch.-parallel & vector & $0.56$ & $1.79$ & $5.65$ & $144$ & $81.07$  & $45.4$ & $54.16$\\
Firefly (Mul-Free) & ch.-parallel & vec+mf & $\mathbf{0.38}$ & $\mathbf{2.63}$ & $\mathbf{8.30}$ & $165$ & $\mathbf{63.20}$ & $\mathbf{24.0}$ & $\mathbf{54.29}$\\
\midrule
\multicolumn{10}{l}{\textit{PTB-XL (12 leads, $L{=}250$, 5-class)}}\\
SpikeMamba (our port) & layer-part. & scalar & $2.97$ & $0.34$ & --     & $109$ & $323.51$ & $961$ & $64.31$\\
\addlinespace[0.12em]
Firefly & layer-part.  & scalar & $3.02$ & $0.33$ & $1.00$ & $109$ & $328.96$ & $993$ & $72.29$\\
Firefly & layer-part.  & vector & $1.30$ & $0.77$ & $2.33$ & $111$ & $144.08$ & $187$ & $72.29$\\
Firefly & ch.-parallel & vector & $0.54$ & $1.85$ & $5.60$ & $123$ & $66.30$  & $35.8$ & $72.29$\\
Firefly (Mul-Free) & ch.-parallel & vec+mf & $\mathbf{0.37}$ & $\mathbf{2.70}$ & $\mathbf{8.16}$ & $146$ & $\mathbf{54.02}$ & $\mathbf{20.0}$ & $72.18$\\
\bottomrule
\end{tabular}
\caption{On-board latency, throughput (\emph{Thru.}), speedup (vs.\ layer-part.\ scalar Firefly), dynamic power (PMBus \texttt{VCCINT} minus $1.16$\,W idle), dynamic energy, \emph{EDP}, and full-test int8 Acc on $100$\,MHz MindCore. \emph{Mapping} contrasts layer-partitioned (\emph{layer-part.}) and channel-parallel (\emph{ch.-parallel}), and \emph{Kernel} lists scalar C, \emph{vector}, and multiplier-free (\emph{vec+mf}). Best per block in \textbf{bold}.}
\label{tab:hw}
\end{table*}

\paragraph{Datasets and Setup.}
We evaluate on three physiological benchmarks under the subject-independent protocol
of Medformer: PTB diagnostic ECG
\citep{goldberger2000physionet} (myocardial infarction
vs.\ healthy control, 15 leads, $L{=}300$), PTB-XL \citep{wagner2020ptbxl} (5-class ECG,
12 leads, $L{=}250$), and ADFTD \citep{miltiadous2023dataset} (3-class
Alzheimer's/frontotemporal EEG, 19 channels, $L{=}256$). All use the
same compact configuration ($N{=}4$, $D{=}64$, $D'{=}128$, $K{=}2$) trained by parallel-scan
surrogate-gradient learning with AdamW \citep{loshchilov2019adamw}. All three are deployed
on the same fabric and verified bit-exact on each full test set (PTB $9368$, ADFTD $14648$,
PTB-XL $39550$ samples): a $2{\times}2$-mesh MindCore SoC~\citep{park2025mindcore} on Xilinx ZCU104 (Vivado 2025.2, $53\%$ LUT, $92\%$ BRAM, $16$ DSPs) at $100$\,MHz on a $64$-bit ring NoC. Its host and three Ibex RV32IMC compute PEs each carry $128$\,KiB local RAM (PTB footprint: $26$/$9$/$7.3$/$2.7$\,KiB for weights/input/gather/scratch) plus a $16$-lane vector unit and spike$\times$int8 matvec accelerator. We report $100$\,MHz cycle latency and PMBus \texttt{VCCINT} dynamic power (minus $1.16$\,W idle, $50$\,ms). Table~\ref{tab:datasets} reports $45$\,nm op-energy ($E_{\mathrm{MAC}}{=}4.6$, $E_{\mathrm{AC}}{=}0.9$\,pJ).
We compare against Medformer, iTransformer~\citep{liu2024itransformer},
MTST~\citep{zhang2024mtst}, Reformer~\citep{kitaev2020reformer}, SpikeMamba~\citep{lee2026spikemamba}, and a parameter-matched vanilla (non-spiking) Mamba, all trained on the
identical split.

\paragraph{Accuracy and Bit-Exactness.}
The FP32 model reaches $87.18\%$, matched at the label level by the $K{=}2$ sequential sweep ($9368/9368$ identical), whereas ideal sequential LIF collapses to $66.87\%$ ($-20.3$\,pp). The
power-of-two int8 pipeline reaches $\mathbf{86.99\%}$ ($8149/9368$, shifting by $-0.19$/$+0.26$/$-0.83$\,pp vs.\ FP32 on PTB/ADFTD/PTB-XL). The
PE firmware matches this integer reference bit-for-bit across all full test sets ($9368$/$14648$/$39550$ samples) on labels, collective spike payloads ($4$ $z$, $5$ $s$ gathers), logits, and membrane states.

\paragraph{Comparison Across Datasets.}
Table~\ref{tab:datasets} places trained FP32 Firefly against four transformer baselines, a
parameter-matched vanilla Mamba, and SpikeMamba under the identical split.
At $73$k parameters, the smallest in the table ($11$--$110\times$ below the transformers),
Firefly matches the strongest baselines across all three datasets (multi-seed FP32: PTB $86.4\pm0.9\%$ for $n{=}5$, ADFTD $54.0\pm0.1\%$ for $n{=}4$, and PTB-XL $73.08\pm0.05\%$ for $n{=}3$): $+6.8$\,pp over SpikeMamba on PTB,
matching Medformer on ADFTD and achieving parity with parameter-matched Mamba on PTB-XL ($73.08\pm0.05\%$ vs.\ $73.09\%$). On PTB its threshold-free AUROC
is the best in the table ($92.84$) and its MI sensitivity is $95.75\%$ (missing $266$ of
$6264$ infarctions); the lower macro-recall ($82.82$) reflects control specificity, i.e.\
false alarms rather than missed infarctions. Under unweighted cross-entropy, minority classes are absorbed (FTD recall $2.8\%$, HYP $12.6\%$), so macro-F1 trails Medformer on ADFTD ($41.50$ vs.\ $50.65$) and PTB-XL ($60.09$ vs.\ $62.02$). Inverse-frequency class weighting on ADFTD ($n{=}3$, Table~\ref{tab:datasets}) lifts macro-F1 to $51.1\pm1.1$ ($+9.6$\,pp) and FTD recall to $40\pm5\%$ ($53.2\pm1.0\%$ Acc, $+9\%$ energy). At $4.2$--$5.3$\,$\mu$J per inference
($2.6$--$3.1$\,$\mu$J multiplier-free, the lowest-energy entry) Firefly is one to three orders below the
transformers ($11$--$15\times$ below iTransformer and $200$--$660\times$ below MTST/Reformer/Medformer) and $20$--$30\times$ below vanilla Mamba.

\paragraph{Hardware Deployment.}
Table~\ref{tab:hw} reports on-board latency, power, and energy across all three datasets
(means over ten runs of $100$ samples; latency deterministic to $1$--$5$ cycles). This
dynamic energy (power\,$\times$\,latency) is an FPGA-fabric figure, distinct from the
$45$\,nm ASIC estimates of Table~\ref{tab:datasets}. On PTB, the $5.68\times$ gain from scalar layer-partitioned ($3.70$\,s) to vector channel-parallel ($0.65$\,s) factors into vector acceleration ($3.70\to 1.56$\,s, $2.37\times$) times matched-kernel parallel mapping ($1.56\to 0.65$\,s, $2.40\times$, $80\%$ of $3\times$). With scalar kernels, channel-parallel runs in $1.39$\,s ($2.66\times$, $89\%$). The
multiplier-free variant reaches $0.44$\,s/sample ($8.38\times$, $1.5$\,ms per $4$\,ms step) and, as latency falls
faster than power rises, cuts per-sample dynamic energy from $421$ to $81$\,mJ. Cycle profiling of PE~0,1 on PTB vector parallel ($65.1$M cycles) attributes $82.7\%$ to compute ($+3.4\%$ uneven $43/43/42$ split), $16.3\%$ to spike pack/unpack, $0.13\%$ to collectives, and $0.8\%$ to head/I/O. Packing overhead, not NoC traffic, thus explains the gap to $3\times$. Across $L{=}300/256/250$, Mul-Free sustains $\approx 148$k cycles/step (latency $\propto L$). Including the $1.16$\,W static FPGA rail, PTB Mul-Free uses $594$\,mJ total ($86\%$ static). On Jetson Orin (batch $1$, $7.4$\,W idle), baselines use dynamic\,/\,total energy $37/111$ (iTransformer), $217/466$ (MTST), $234/488$ (Reformer), and $537/1{,}525$\,mJ (Medformer), so Firefly is $2.7$--$6.7\times$ lower dynamically than MTST/Reformer/Medformer ($2.2\times$ above iTransformer) at $20\times$ lower dynamic power. SpikeMamba, which we ported to MindCore under the same scalar toolchain, runs at
$2.97$--$3.57$\,s with no channel-parallel path (our multiplier-free run is
$7.8$--$8.1\times$ faster and more accurate), and its int8
deployment loses $2.4$/$2.6$/$8.6$\,pp across PTB/ADFTD/PTB-XL whereas ours is bit-exact.

\begin{figure}[t]
\centering
\includegraphics[width=0.97\linewidth]{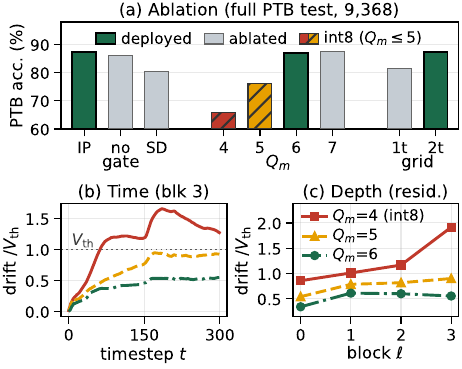}
\caption{Ablation and the state-precision bottleneck (full PTB test set).
(a) Accuracy per ablated choice, grouped by axis, deployed in green ($y$ from $60\%$;
gate FP32, precision/grid int8). The int8-state cases ($Q_m{\le}5$, red/amber)
collapse because state-quantization error compounds without normalization: drift vs.\ the
$Q_m{=}7$ reference (in $V_{\mathrm{th}}$ units) along (b) time ($L{=}300$) and (c) depth.
int8 ($Q_m{=}4$) crosses $V_{\mathrm{th}}$; int16 ($Q_m{\ge}6$) stays bounded.}
\label{fig:compound}
\end{figure}

\paragraph{Fully Multiplier-Free Deployment.}
The two-term
additive form~\eqref{eq:apot} changes full-test-set int8 accuracy by $+0.42/+0.13/-0.11$\,pp across PTB/ADFTD/PTB-XL \emph{without any retraining}, while cutting
estimated op-count energy by about $40\%$. Leaving the block structure and collective schedule
unchanged, it deploys as a drop-in profile on the same channel-parallel hardware: over the
full $9368$-sample PTB test set its predictions are identical to the single-core int8
reference ($8189/9368$, $87.41\%$).

\begin{table}[t]
\centering
\small
\setlength{\tabcolsep}{4pt}
\begin{tabular}{lccc}
\toprule
\textbf{Configuration} & \textbf{Acc.\,(\%)} & \textbf{$\Delta$\,(pp)} & \textbf{SFR\,(\%)}\\
\midrule
\multicolumn{4}{l}{\textit{Recurrence dynamics} (FP32)}\\
\quad $K{=}2$ causal sweep & \textbf{87.18} & --      & 16.0\\
\quad ideal sequential LIF & 66.87          & $-20.3$ & --\\
\midrule
\multicolumn{4}{l}{\textit{Gate}}\\
\quad input-projected  & \textbf{87.18} & --      & 16.0\\
\quad none             & 85.97          & $-1.2$  & 17.3\\
\quad state-dependent  & 80.48          & $-6.7$  & 10.0\\
\midrule
\multicolumn{4}{l}{\textit{State precision} $Q_m$}\\
\quad $Q_m{=}4$        & 65.87          & $-21.1$ & \\
\quad $Q_m{=}5$        & 76.30          & $-10.7$ & \\
\quad $Q_m{=}6$        & \textbf{86.99} & --      & \\
\quad $Q_m{=}7$        & 87.61          & $+0.6$  & \\
\midrule
\multicolumn{4}{l}{\textit{Multiplier-free grid}}\\
\quad 1-term           & 81.36          & $-6.1$  & \\
\quad 2-term           & \textbf{87.41} & --      & \\
\bottomrule
\end{tabular}
\caption{Ablation on the full PTB test set ($9368$), grouped by axis; $\Delta$\,(pp) is
accuracy vs.\ the deployed choice and \emph{SFR} the mean spike-firing rate (dynamics/gate axes).
Dynamics/gate report FP32 accuracy, precision and grid int8; deployed in \textbf{bold}.}
\label{tab:quant}
\end{table}

\paragraph{Ablation Study.}
Table~\ref{tab:quant} ablates the design and deployment choices on the full PTB test set
(Fig.~\ref{fig:compound}a).

\emph{Recurrence.} With identical PTB weights, $K{=}2$ gives $87.18\%$ vs.\ $66.87\%$ ($-20.3$\,pp) for ideal LIF.

\emph{Gate.} The input-projected gate is the most accurate and the only channel-parallelizable
choice: removing the gate costs $1.2$\,pp ($87.2\!\to\!86.0$), while a sequential
state-dependent gate that reads the running membrane, trained under the identical budget and initialization, does worse still ($80.5$) because it
over-suppresses spikes (firing rate $16.0\%\!\to\!10.0\%$) and loses information, besides
being unparallelizable.

\emph{State precision.} Weights are essentially free (per-tensor $87.14\%$ vs.\ per-channel int8 $86.99\%$),
but the recurrent state is the whole problem: a uniform int8 state ($Q_m{=}4$) collapses to
$65.9\%$ and recovers to $87.0\%$ only at $Q_m{=}6$, because without normalization
state-quantization error compounds along time and depth (Fig.~\ref{fig:compound}: int8 drift reaches $1.9\,V_{\mathrm{th}}$, int16 stays near $0.5\,V_{\mathrm{th}}$) until the
accumulated drift exceeds $V_{\mathrm{th}}$ and flips spikes. On a $32$-bit PE, int16 adds zero cycles and $\le 3$\,KiB RAM, and calibration over
$256$ unlabeled training windows raises $Q_m$ where int8 would cross $V_{\mathrm{th}}$.

\emph{Multiplier-free grid.} Snapping the leak, projections, and readout to a single power of
two (also training-free, no QAT) drops int8 to $81.36\%$ because the per-channel leak
$\alpha\!\approx\!0.9$ can only reach $0.875/0.9375$; the two-term additive grid restores
$87.41\%$, the deployed multiplier-free configuration, at no cost.

State precision and the multiplier-free grid probe the same weakness: the
precision-critical quantities are the ones inside the recurrence (the state and its leak),
where integer error compounds along time and depth, whereas the feedforward gate tolerates
removal at only $1.2$\,pp. The design thus spends its precision where the recurrence carries it.

\section{Conclusion}

Firefly is a spike-driven state-space model whose accumulate-only backbone and
schedule-invariant gated recurrence let a parallel-scan-trained model deploy as a
constant-state sequential sweep with no train--deploy gap, and whose power-of-two integer
pipeline runs bit-exactly on the MindCore neuromorphic SoC. In its deployed form the pipeline
is fully multiplier-free (Mul-Free Firefly): two-term additive powers of two remove the
residual scalar multiplies (leak, gate, and projections), so the entire spike core runs
with no multiplier, training-free, at $0.44$\,s/sample. Realized
channel-parallel on real hardware at sub-watt dynamic power, this puts the full diagnostic
pipeline on-device, a step toward low-power, real-time monitoring on wearable and
implantable devices. Two caveats scope these results: they cover three benchmarks ($L{=}250$--$300$) on one
$100$\,MHz FPGA prototype, where latency and static rail energy reflect the prototype
clock ($13$ collectives/sample, while gather payloads scale as channels\,$\times\,L$ bits, hops grow with PE count, and weights and buffers must fit $128$\,KiB/PE); the two-term grid, within $0.4$\,pp here, presumes
leaks and projections a shift-and-add form can approximate. We are extending Firefly to
longer sequences, stronger baselines, and streaming inference from the constant-state
schedule.

\section*{Acknowledgments}
This work was supported by the Technology Innovation Program (RS-2026-25615326) funded by
the Ministry of Trade, Industry and Resources (MOTIR, Korea), and by the National
Research Foundation of Korea (NRF) grants funded by the Korean government (MSIT)
(RS-2026-25600356 and RS-2024-00358054).

\begin{small}
\bibliography{aaai2027}
\end{small}

\end{document}